\documentclass[10pt,twocolumn,letterpaper]{article}
\usepackage[]{cvpr}
\usepackage{cuted}
\usepackage{float}

\usepackage{caption}

\usepackage{amsmath,amsfonts,bm}

\def\eqref#1{equation~\ref{#1}}

\def\1{\bm{1}}

\DeclareMathAlphabet{\mathsfit}{\encodingdefault}{\sfdefault}{m}{sl}
\SetMathAlphabet{\mathsfit}{bold}{\encodingdefault}{\sfdefault}{bx}{n}

\definecolor{cvprblue}{rgb}{0.21,0.49,0.74}
\usepackage[pagebackref,breaklinks,colorlinks,allcolors=cvprblue]{hyperref}
\def\confName{CVPR}
\def\confYear{2027}
\title{Leveraging Ecological Context in Biological Foundation Models at Scale}
\author{
Ross J. Gardiner\textsuperscript{1,2} \quad
Benno I. Simmons\textsuperscript{2,*} \quad
Sareh Rowlands\textsuperscript{3,*}\\[0.5em]
\textsuperscript{1}Department of Mathematics and Statistics\\
\textsuperscript{2}Centre for Ecology and Conservation\\
\textsuperscript{3}Department of Computer Science\\
University of Exeter, United Kingdom\\[0.5em]
\textsuperscript{*}Equal contribution
}
\usepackage{hyperref}
\begin{document}
\maketitle
\begin{strip}
    \centering
\includegraphics[width=0.67\textwidth]{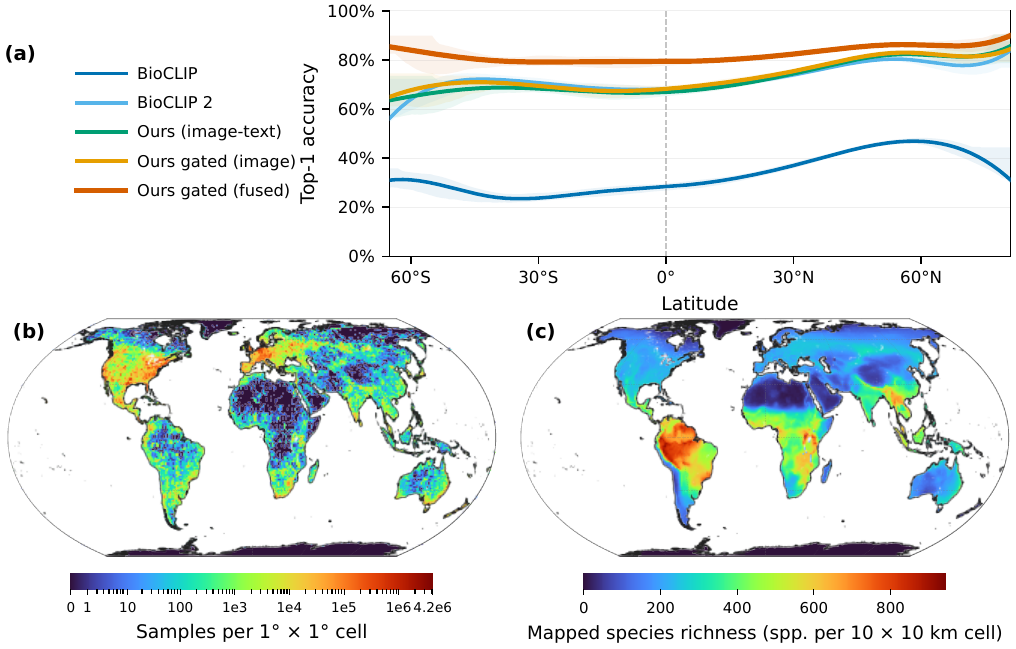}

    \captionsetup{hypcap=false}

    \captionof{figure}{
        Geographic variation in model performance, available training data, and biodiversity richness. \textbf{(a)} Top-1 taxonomic retrieval accuracy across latitudes for BioCLIP, BioCLIP 2, and variants of our model. Smoothed curves highlight geographic variation in accuracy and gains from contextual information. \textbf{(b)} Global distribution of GBIF observation data, binned into $1^\circ \times 1^\circ$ grid cells. \textbf{(c)} Estimated terrestrial species richness derived from expert-curated biodiversity maps (production described in Supplementary~\ref{app:biodiversity-map}). Differences between \textbf{(b)} and \textbf{(c)} illustrate the (especially North-South) mismatch between data availability and regions of high biodiversity richness.
    }
    \captionsetup{hypcap=true}
    \label{fig:main}
\end{strip}

\begin{abstract}
Expert species identification is informed not only by an organism's appearance but also by its geographical location and the time at which it is observed. Yet biological foundation models are trained predominantly from images and text, without exploiting readily available ecological context. We introduce a framework that incorporates geographic location and time of day and year directly into the semantic space of biological vision--language models. Using a novel dataset of more than 50 million multimodal observations, we train an ecological context encoder aligned to the BioCLIP~2 embedding space and an adaptive fusion mechanism combining ecological and visual evidence learned per-observation. Unlike conventional geographic-prior approaches that rely on fixed species-specific classification heads, our method preserves the flexible text-based retrieval interface of CLIP-based models, representing candidate taxa through their text embeddings. Across held-out species-recognition benchmarks, including novel biodiversity-weighted evaluation sets designed to better reflect biodiversity-rich regions underrepresented by observation effort, ecological context consistently improves recognition performance when combined with visual representations. Improvements are particularly pronounced on biodiversity-weighted benchmarks and at lower and southern latitudes. Our results demonstrate that large-scale ecological metadata provides a complementary modality for biological foundation models and offers a scalable route toward geographically robust biodiversity recognition.




\end{abstract}

\makeatletter
\@namedef{r@app:biodiversity-map}{{A.1}{1}}
\@namedef{r@app:dataset}{{A.3}{1}}
\@namedef{r@app:further}{{A.7}{4}}
\@namedef{r@app:latitudes}{{A.6}{3}}
\@namedef{r@app:loss}{{A.2}{1}}
\@namedef{r@app:mlp}{{A.4}{3}}

\makeatother

\section{Introduction}

Identifying an organism from its appearance alone can be difficult, particularly when species share similar visual characteristics or when images provide limited distinguishing information \cite{terry2020naturalist,lawrence2026realbirdid}. Experts often use geographical location and observation time to provide valuable additional evidence, helping to distinguish between plausible taxonomic identities \citep{alderfer2007national}. Recent advances in vision--language models (VLMs) have enabled the development of biological foundation models trained on increasingly large and taxonomically diverse datasets \citep{stevens2024bioclip,gu2025bioclip2}. By learning a shared representation of images and taxonomic text, these models support flexible recognition across large taxonomies. However, they are trained predominantly through image--text supervision, despite the widespread availability of geographical coordinates and timestamps in biodiversity observation records \citep{gbifdatatrends}. This leaves a substantial source of ecological information largely unused in biological VLMs.

The value of observational information for fine-grained recognition is well established. Early approaches estimated spatiotemporal species priors from observation records and subsequent neural methods learned representations whose predictions could be combined with visual classifiers \citep{berg2014birdsnap,macaodha2019presence}. However, conventional neural priors rely on species-specific output parameters tied to their training taxonomy. More recent approaches have investigated language-conditioned geographical representations for species-distribution modelling \citep{hamilton2024combining,sastry2023ld}, demonstrating that geographical predictions need not be restricted to fixed taxonomic vocabularies. Here, we investigate a related but distinct question: how can ecological priors be incorporated into the existing taxonomic semantic space of a biological VLM, allowing contextual and visual information to contribute to taxonomic identification at scale?

We investigate this problem using BioCLIP~2 and introduce an ecological encoder that jointly represents geographical location, time of year, and time of day, mapping this information into the model's taxonomic semantic space. Our central design choice is to align ecological context with pretrained taxonomic text embeddings, rather than visual representations. This allows the encoder to learn associations between spatiotemporal context and taxonomic identity independent from visual appearance. We subsequently adapt these representations for multimodal recognition, combining ecological and visual evidence through the shared text-based retrieval interface. We investigate both fixed-weight fusion and a learned observation-specific gate to account for differences in the usefulness of contextual information. Unlike conventional species-specific geographical priors, our formulation does not require a separate classification head, and additional candidate taxa can be represented through their text embeddings without modifying the ecological encoder architecture.

Studying ecological alignment at the scale of biological foundation models presents additional challenges. Biodiversity observations follow highly long-tailed taxonomic distributions, with many taxa represented by relatively few records. Furthermore, observation effort is distributed unevenly across the globe, with repositories such as GBIF heavily concentrated in the Global North, despite the greater species richness found across many tropical regions \citep{rohde1992latitudinal,beck2014spatial,meyer2016range,boakes2010distorted}. Learning from this diversity therefore requires substantial observational scale and broad geographical and taxonomic coverage. We construct a multimodal biodiversity corpus containing more than 50 million image--taxonomy--context triplets spanning 151.7K taxa, with procedures to mitigate prominent sampling biases and control overlap with existing foundation-model training data. We additionally introduce biodiversity-weighted evaluation benchmarks to investigate recognition under geographical distributions that place greater emphasis on regions of high species richness.

Our experiments demonstrate that ecological context provides substantial complementary information for taxonomic recognition. Although contextual information alone is considerably less discriminative than visual evidence, combining the two substantially improves retrieval performance across our evaluation benchmarks, with particularly large gains on biodiversity-weighted distributions. These results establish that routinely available ecological metadata can be incorporated into the taxonomic retrieval framework of a biological foundation model and provide an additional source of information for recognition at scale.


\section{Related Work}
\label{gen_inst}
\subsection{Biological Foundation Models}

Large-scale pretrained models have become increasingly effective for biological image recognition \cite{vanhorn2021benchmarking, nguyen2024insectfoundation}. General-purpose self-supervised models such as DINO \citep{oquab2024dinov2} have demonstrated strong transfer to natural imagery \citep{gu2025bioclip2}. More recently, biological vision--language models have adopted the CLIP paradigm \cite{radford2021clip}, learning to support recognition across large taxonomies. BioCLIP \citep{stevens2024bioclip} aligns organism images with textual representations of the taxonomic hierarchy, enabling recognition through similarity to candidate taxonomic embeddings rather than a fixed classification head. Subsequent approaches, including BioCLIP~2 \citep{gu2025bioclip2} and BioTrove \citep{yang2024biotrove}, have substantially increased the scale of biological vision--language training. While this scaling provides increasingly capable visual representations, their training objectives predominantly rely on image-text supervision. Our work investigates how their existing taxonomic semantic spaces can be extended to incorporate ecological evidence.

\subsection{Geospatial Priors for Ecological Recognition}

Geographical and temporal information have long been used to provide contextual evidence for fine-grained species recognition. Early approaches estimated spatiotemporal species priors directly from observation records using statistical techniques. For example, BirdSnap \citep{berg2014birdsnap} used adaptive kernel density estimation to construct species-specific geographical and temporal priors, which could be combined with image-classifier predictions. As this can incur substantial overheads for estimates over large collections of observation, subsequent works sought to use neural networks to learn compact representations of these priors. 

\citet{macaodha2019presence} introduced a spatiotemporal prior trained from presence-only observations. This learned a shared geographical representation with species-specific output logits. Combining the resulting predictions with image-classifier outputs substantially improved fine-grained recognition. Related approaches, incorporate geographical information into visual recognition \citep{chu2019geoaware} and use geographical coordinates and dates to condition visual features \citep{yangdynamicmlp}. More recently, SINR \citep{cole2023sinr} demonstrated that neural representations could be used to estimate geographical distributions for tens of thousands of species from large scale occurrence datasets. These methods clearly establish the value of neural representations for learning contextual priors; although each relies on making species-specific predictions which are constrained by their training taxonomies. 

Recent work has moved to language-conditioned geographical representations: for species distribution monitoring \citep{sastry2023ld} and species range estimation \citep{hamilton2024combining}. These methods demonstrate that geographical representations can be associated with species through language. Here, we investigate how this can be used to condition the semantic space of a biological vision--language model for taxonomic recognition. 

\subsection{Multimodal Representation Learning}

Contrastive learning provides a mechanism for aligning heterogeneous information sources within a shared embedding space \citep{radford2021clip,girdhar2023imagebind}. Within biology, CLIBD \citep{gong2025clibd} jointly represents images, DNA barcodes, and taxonomic text; TaxaBind \citep{sastry2025taxabind} learns a unified representation across ground-level imagery, geographical location, satellite imagery, environmental features, audio, and taxonomy. TaxaBind uses ground-level imagery as its binding modality, allowing other representations to be aligned through image-paired observations \citep{girdhar2023imagebind}. More recently, BioVITA \citep{shinoda2026biovita} extends BioCLIP~2 through visual--textual--acoustic alignment, demonstrating the benefits of incorporating additional biological modalities into pretrained vision--language models.

Related work has also investigated learning general-purpose geographical representations. GeoCLIP \citep{cepeda2023geoclip} aligns geographical coordinates with photographic imagery, while SatCLIP \citep{klemmer2025satclip} learns location representations through alignment with satellite imagery. These approaches provide geographical embeddings that can be transferred to downstream tasks without requiring species-specific occurrence supervision.

Our work builds upon these approaches while differing in three key respects. First, we jointly encode geographical location, time of year, and time of day within a single ecological context representation, capturing spatial, seasonal, and diel information relevant to taxonomic recognition. Second, rather than using imagery as our alignment target, as in \cite{sastry2025taxabind, shinoda2026biovita, girdhar2023imagebind}, we initially align ecological context directly with pretrained taxonomic text embeddings. This allows the ecological encoder to learn associations between spatiotemporal context and taxonomic identity independently of visual appearance, while retaining compatibility with the shared semantic space of a biological VLM. Third, we investigate this formulation at substantially greater observational and taxonomic scale than previous biological multimodal alignment approaches, using more than 50 million observations spanning 151.7K taxa. This scale is enabled by our focus on inexpensive observational metadata routinely recorded across biodiversity datasets, without requiring additional modalities such as satellite imagery or audio. 

\section{Method}
\label{headings}
\subsection{Ecological Priors in Shared Semantic Space}
\label{sec:problem}

Each sample $i$ consists of an image $x_i$, taxonomic label $y_i$, and spatiotemporal metadata $m_i$, comprising latitude $\mathrm{lat}_i$, longitude $\mathrm{lon}_i$, day of year $d_i$, and hour of day $h_i$. We start from a pretrained biological VLM with image encoder $f_V$ and text encoder $f_T$, which map images and taxonomic text into a shared $D$-dimensional semantic space. We introduce an ecological encoder $f_E$ that maps $m_i$ into the same space, yeilding ecological representation $e_i$.

Our central design choice is motivated by the observation that geospatial priors are substantially less accurate than visual models in isolation, but their combination improves recognition, suggesting that the two capture complementary information. We therefore initially learn ecological associations independently of visual appearance, using taxonomic text as a common semantic reference through which both modalities can contribute to recognition. Unlike image-anchored approaches \citep{sastry2025taxabind}, we align ecological context directly with taxonomic text. Furthermore, representing taxa through pretrained text embeddings rather than species-specific output parameters allows additional taxa to be queried without modifying the ecological encoder, supporting large and evolving taxonomic vocabularies.

\subsection{Ecological Context Encoder}
\label{sec:legacy-2}

The ecological encoder captures geographic variation across multiple spatial scales together with seasonal and diel structure. Following GeoCLIP~\citep{cepeda2023geoclip}, we first project latitude and longitude using the Equal Earth projection \citep{savric2019equalearth},
\begin{equation}
\label{eqn:EE}
p_i =
\pi(\mathrm{lat}_i,\mathrm{lon}_i)
\in \mathbb{R}^{2}.
\end{equation}
We represent \(p_i\) at three spatial scales, \(\sigma\in\{1,16,256\}\), using independent Gaussian random Fourier feature mappings \citep{rahimi2007random},
\begin{equation}
\label{eqn:rff}
\phi_i^{(\sigma)}(p_i)
\in \mathbb{R}^{512}.
\end{equation}
Each mapping samples 256 Fourier frequencies, producing 512 sine--cosine features. The three frequency scales allow the encoder to represent both broad and fine-grained geographic variation.

Day of year \(d_i\) and hour of day \(h_i\) are cyclic variables with known periodicities, and are therefore encoded using paired sine and cosine components, with a 366-day period to accommodate leap years:
\begin{equation}
\label{eqn:time}
\begin{aligned}
c_i = \bigg[
&\sin\left(\frac{2\pi h_i}{24}\right),
\cos\left(\frac{2\pi h_i}{24}\right),\\
&\sin\left(\frac{2\pi d_i}{366}\right),
\cos\left(\frac{2\pi d_i}{366}\right)
\bigg].
\end{aligned}
\end{equation}
For each spatial scale, the temporal encoding is concatenated with the corresponding Fourier representation,
\begin{equation}
\label{eqn:zi}
z_i^{(\sigma)}
=
\left[\phi_i^{(\sigma)}(p_i);c_i\right]
\in \mathbb{R}^{516}.
\end{equation}

Each \(z_i^{(\sigma)}\) is processed by an independent branch comprising three fully connected 1024-unit layers with ReLU activations, followed by a linear projection to the 768-dimensional BioCLIP~2 embedding space. The three scale-specific outputs are summed to produce the final ecological representation \(e_i\). This preserves separate processing of geographic structure at different spatial frequencies while incorporating seasonal and diel context into each branch.

\begin{figure}
    \centering
    \includegraphics[width=\linewidth]{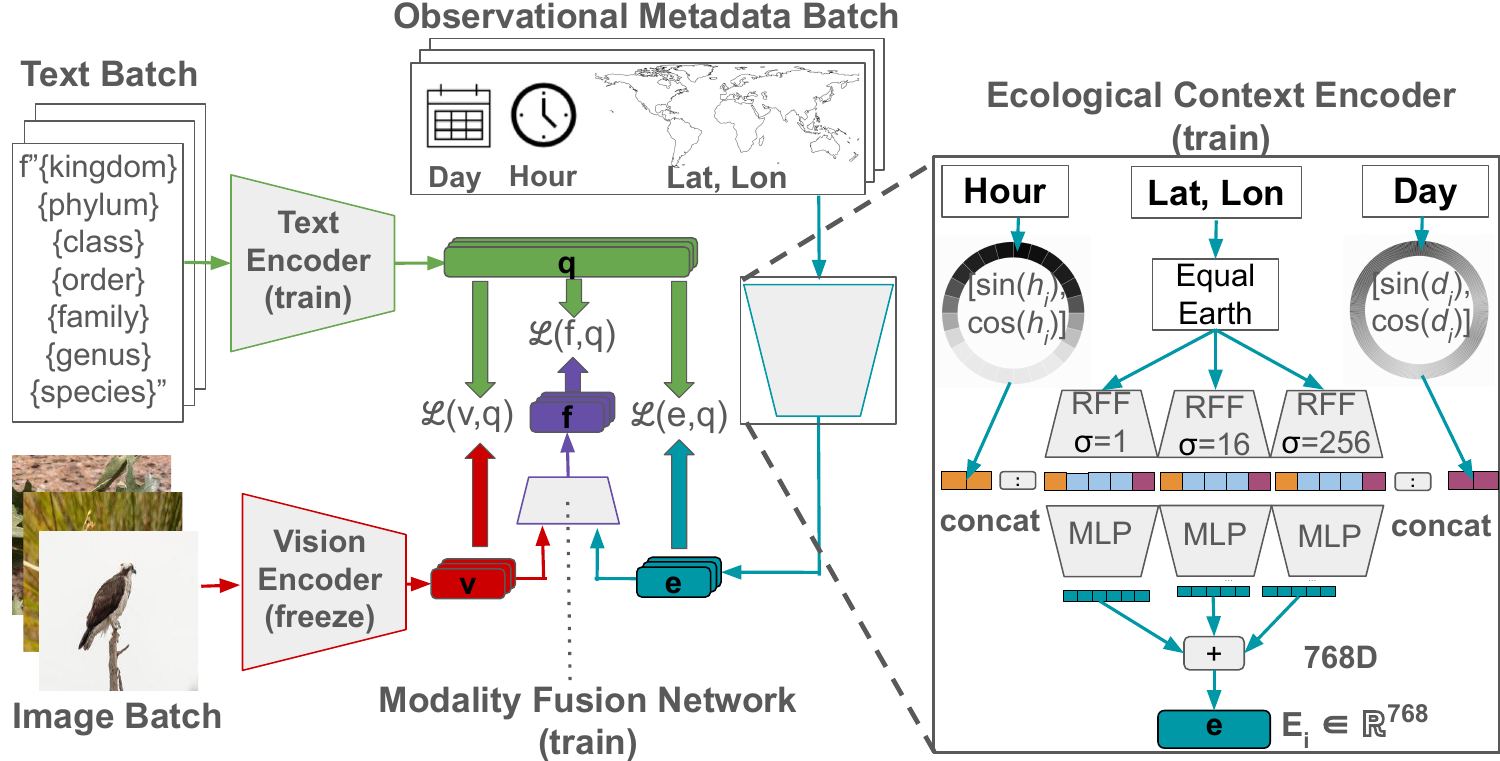}
    \caption{Architecture overview of the proposed multimodal framework. Taxonomic text is passed through the trainable text encoder to produce text embeddings ($q$), images are encoded by the frozen vision encoder to produce visual embeddings ($v$). Geographic and temporal metadata are processed by the ecological context encoder to produce 768-dimensional context embeddings ($e$). Our fusion network adaptively combines ($v$) and ($e$) to produce fused embeddings ($f$) per sample. Contrastive training objectives between the visual, ecological, fused, and text representations are denoted by $\mathcal{L}$. Training proceeds in three stages, with the fusion network trained separately after multimodal adaptation.}
    \label{fig:architecture}
\end{figure}

\subsection{Vision--Context Fusion}
\label{sec:fusion}

The relative reliability of visual and ecological evidence varies across observations. We $L_2$-normalise $v_i$ and $e_i$ to obtain $\hat v_i$ and $\hat e_i$, then predict an observation-specific vector gate $g_i\in(0,1)^D$ from their concatenation. The gate controls their dimension-wise weighted combination, $f_i$:
\begin{equation}
\label{eqn:gate}
g_i =
\mathrm{sigmoid}\left(
\mathrm{MLP}\left([\hat v_i;\hat e_i]\right)
\right).
\end{equation}
\begin{equation}
\label{eqn:fusion}
f_i
=
g_i\odot\hat v_i
+
(1-g_i)\odot\hat e_i.
\end{equation}
where $\odot$ denotes element-wise multiplication. As the elements of $g_i\to1$, $f_i$ relies more on visual evidence; as they approach 0, it relies more on ecological context. The vector gate allows the relative contribution of each modality to vary across embedding dimensions. Because both modalities share the same semantic space, $f_i$ remains directly comparable with taxonomic text embeddings for retrieval. If ecological context is unavailable, inference can use the visual representation alone.
\subsection{Training Procedure}
\label{sec:legacy-3}

\paragraph{Stage 1: Ecological--text alignment.}

We first train the ecological encoder while keeping the BioCLIP~2 image and text encoders frozen; no image information is used. Following \citep{sastry2025taxabind}, we optimise a multi-positive InfoNCE \citep{oord2018cpc} objective $\mathcal{L}(e,q)$, treating observations of the same taxon within a minibatch as positives (Supplementary~\ref{app:loss}). This aligns the randomly initialised ecological encoder to BioCLIP~2's existing taxonomic semantic space.

\paragraph{Stage 2: Multimodal adaptation.}

We initialise the ecological encoder from Stage~1 and jointly optimise it with the text encoder, while keeping the visual encoder frozen. We use a summative loss,  $\mathcal{L} = \mathcal{L}(e,q) + \mathcal{L}(v,q)$. The ecological--text loss maintains alignment between ecological context and taxonomic text, while the visual--text loss encourages the adapted text representations to remain compatible with the frozen visual encoder. No fusion module is trained at this stage.

\paragraph{Stage 3: Adaptive fusion.}
Finally, we freeze the image, text, and ecological encoders and train the vector gating network for a single epoch using the fused--text contrastive objective $\mathcal{L}(f,q)$. This learns observation-specific, dimension-wise weights for combining visual and ecological representations. We initialise all $D$ gate dimensions to 0.5 by zero-initialising the MLP's final layer and applying Xavier initialisation to its hidden layer.

\section{Dataset}
\subsection{Foundation-scale Biodiversity Corpus}

Existing biodiversity datasets provide complementary combinations of scale, taxonomic coverage, and metadata, but none jointly provide the number of observations, species diversity, and observation-level spatial and temporal information required for our study (Table~\ref{tab:dataset_comparison}). We therefore construct a new corpus from image-bearing occurrence records provided by GBIF. We initially retrieve approximately 160 million observations with taxonomic annotations, geographic coordinates, observation date, and observation time. Because GBIF sampling effort is highly non-uniform, we spatially and temporally downsample the corpus to reduce prominent sampling biases while retaining broad geographic and taxonomic coverage; full details of this and the entire filtering and balancing procedure are provided in Supplementary~\ref{app:dataset}. Our resulting corpus contains over 50 million image--taxonomy--metadata triplets spanning 151.7K taxa. Each observation includes geographic coordinates, day of year, and time of day in addition to its image and taxonomic annotation.

GBIF also contributes substantially to TreeOfLife-200M, the pretraining dataset used by BioCLIP~2~\citep{gu2025bioclip2}. We therefore preserve GBIF occurrence identifiers throughout dataset construction and cross-reference our corpus against TreeOfLife-200M. Overlapping occurrences are permitted during training but excluded from all validation and test sets, ensuring that evaluation is performed on occurrences not matched to the BioCLIP~2 pretraining corpus. Also, because TreeOfLife-200M is constructed from a large fraction of image-bearing GBIF records, and GBIF itself aggregates substantial numbers of observations originating from platforms such as iNaturalist, prior established biodiversity benchmarks derived from the same sources (e.g. \cite{sastry2025taxabind, vanhorn2021benchmarking, vendrow2024inquire}) may also contain overlap with pretraining data. We do not attempt to quantify this for external benchmarks here. Instead, we construct our own dedicated evaluation sets from the non-overlapping portion of our corpus. 

\subsection{Evaluation Sets}
\label{sec:legacy-4}

\begin{figure}[t]
    \centering
    \includegraphics[width=\linewidth]{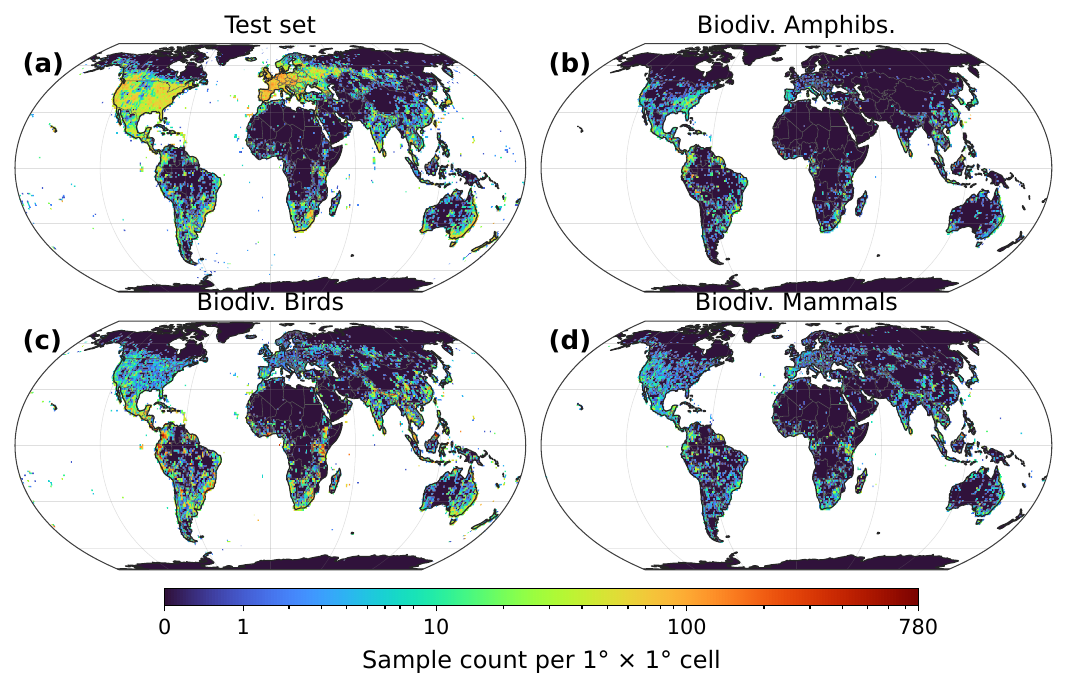}

    \caption{
        Geographic distribution of samples in the evaluation partitions:
        \textbf{(a)} Test set,
        \textbf{(b)} Biodiv. Amphibs,
        \textbf{(c)} Biodiv. Birds, and
        \textbf{(d)} Biodiv. Mammals.
        Geographic distributions show the number of samples per world grid cell.
    }
    \label{fig:testset_spatial_distribution}
\end{figure}

We construct validation and test partitions reserving approximately 1\% of eligible observations each for random held-out validation and test sets. Because a random sample continues to reflect the distribution of GBIF observation effort, we construct additional biodiversity-weighted evaluation sets for birds, mammals, and amphibians using global species-richness maps from \texttt{BiodiversityMapping.org}~\citep{jenkins2013global,pimm2014biodiversity}, derived from BirdLife International range maps for birds~\citep{birdlife2018distribution} and IUCN range maps for mammals and amphibians~\citep{iucn2018redlist}. For each taxonomic group, held-out occurrences are sampled preferentially from regions of high mapped species richness, producing complementary evaluation distributions that are less dominated by the geographic concentration of observation effort. The complete sampling procedure and benchmark statistics are provided in Supplementary~\ref{app:dataset}. Figures~\ref{fig:training_data_distribution} and \ref{fig:testset_spatial_distribution} illustrate some distributions of the training and evaluation partitions.

\begin{table*}[t]
\centering
\small
\setlength{\tabcolsep}{4pt}
\caption{
Comparison with existing large-scale biodiversity datasets.
A checkmark indicates that the corresponding modality is available at the observation level.
}
\label{tab:dataset_comparison}
\label{tab:dataset}
\begin{tabular}{lrrccccc}
\toprule
Dataset &
\# Samples &
\# Taxa &
Taxonomic &
Image &
Location &
Day-of-year &
Time-of-day \\
\midrule

Insect-1M \cite{nguyen2024insectfoundation}
& 1M
& 34.2K
& \checkmark
& \checkmark
& --
& --
& -- \\

TreeOfLife-10M \cite{stevens2024bioclip}
& 10.1M
& 454.1K
& \checkmark
& \checkmark
& --
& --
& -- \\

BioTrove \cite{yang2024biotrove}
& 161.9M
& 366.6K
& \checkmark
& \checkmark
& --
& --
& -- \\

TreeOfLife-200M \cite{gu2025bioclip2}
& 213.9M
& 867.5K
& \checkmark
& \checkmark
& --
& --
& -- \\

BIOSCAN-5M \cite{gharaee2024bioscan}
& 5.15M
& 22.6K
& \checkmark
& \checkmark
& \checkmark
& --
& -- \\

TaxaBind / TaxaBench-8k \cite{sastry2025taxabind}
& 8.8K
& 2.2K
& \checkmark
& \checkmark
& \checkmark
& --
& -- \\

CrypticBio \cite{manolache2026crypticbio}
& 166.5M
& 67.1K
& \checkmark
& \checkmark
& \checkmark
& \checkmark
& -- \\

iNaturalist-2021 \cite{vanhorn2021benchmarking}
& 2.7M
& 10K
& \checkmark
& \checkmark
& \checkmark
& \checkmark
& -- \\

Ours
& 50M
& 151.7K
& \checkmark
& \checkmark
& \checkmark
& \checkmark
& \checkmark \\

\bottomrule
\end{tabular}
\end{table*}
\begin{figure}[t]
    \centering
    \includegraphics[width=0.7\linewidth]{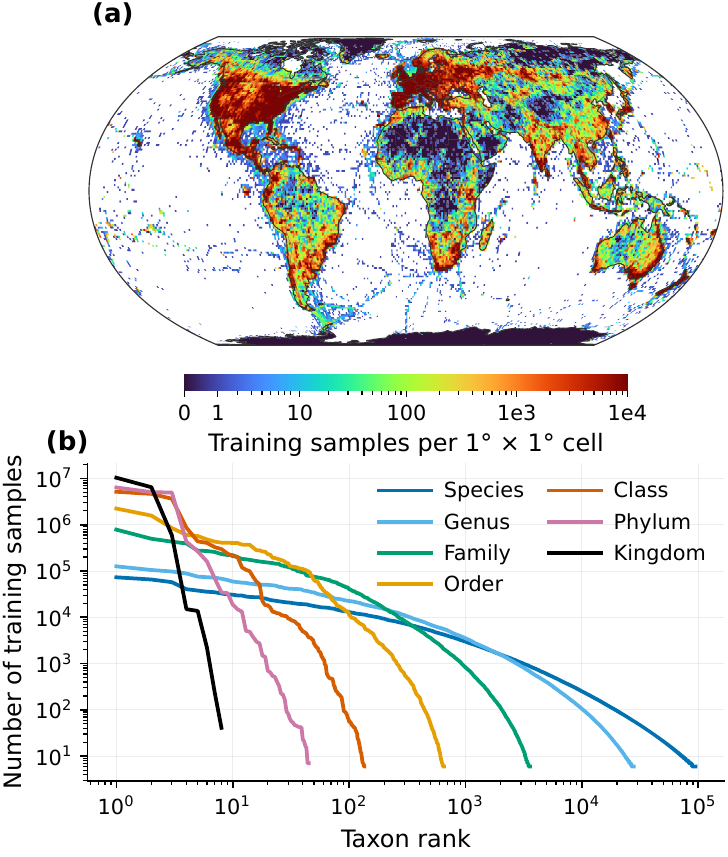}

    \caption{
        Distributions of training data.
        \textbf{(a)} Geographic and \textbf{(b)} taxonomic (showing number of samples at each level of the taxonomic tree) distribution of the training data.
    }
    \label{fig:training_data_distribution}
\end{figure}

\section{Experiments}

We evaluate four questions: (1) does ecological context alone capture taxonomic information? (2) does combining ecological and visual information improve recognition? (3) at what latitudes does ecological context provide the greatest benefit? and (4) does ecological structure emerge in the learned representation? Retrieval ranks $L_2$-normalised candidate taxonomic text embeddings by cosine similarity to the query. R@$k$ denotes the proportion of observations for which the
correct taxon appears among the top $k$ retrieved candidates.
\subsection{Does Ecological Context Capture Taxonomic Information? }
\label{ecological-taxonomic}
We first test whether ecological context alone contains sufficient taxonomic signal to support retrieval in the BioCLIP~2 semantic space. After Stage~1 training, we retrieve among all 31,463 taxonomic names in the test set using cosine similarity between ecological and taxonomic text embeddings (Table~\ref{tab:ecological_encoder_ablation}). We ablate the information available to the ecological encoder, progressing from location alone to location with day-of-year and time-of-day. We additionally compare our multi-scale RFF spatial encoding with a capacity-matched MLP receiving the same location and cyclic temporal inputs; full architectural details are provided in Supplementary~\ref{app:mlp}.

Location features provide substantial taxonomic information, achieving 3.934\% R@5 compared with 0.0159\% under random retrieval. Adding day-of-year improves retrieval across all ranks, while time-of-day further increases R@5 to 4.376\%, R@50 to 16.883\%, and R@100 to 23.954\%, despite a small decrease in R@1. Thus, the full model retrieves the correct taxon within its top 100 candidates for nearly a quarter of observations. The full RFF encoder also outperforms the capacity-matched MLP at R@5 (4.376\% versus 3.080\%) and R@100 (23.954\% versus 20.897\%), supporting the use of multi-scale spatial features for ecological retrieval.

\begin{table*}[t]
\centering
\small
\setlength{\tabcolsep}{5pt}
\caption{
Ablation of ecological encoder architecture and input modalities.
We report recall at ranks 1, 5, 50, and 100 (\%) on the test set,
retrieving among 31,463 candidate taxa.
Random chance assumes uniformly random candidate rankings.
Best results are shown in \textbf{bold}.
}
\label{tab:ecological_encoder_ablation}

\begin{tabular}{lccccccc}
\toprule
Encoder &
Location &
Day of year &
Time of day &
R@1 (\%) &
R@5 (\%) &
R@50 (\%) &
R@100 (\%) \\
\midrule

Random chance
& -- & -- & --
& 0.00318 & 0.0159 & 0.1589 & 0.3178 \\

RFF
& \checkmark & -- & --
& 1.389 & 3.934 & 14.703 & 21.042 \\

RFF
& \checkmark & \checkmark & --
& \textbf{1.504} & 4.237 & 15.854 & 22.626 \\

RFF
& \checkmark & \checkmark & \checkmark
& 1.460 & \textbf{4.376} & \textbf{16.883} & \textbf{23.954} \\

MLP
& \checkmark & \checkmark & \checkmark
& 0.8858 & 3.080 & 14.032 & 20.897 \\

\bottomrule
\end{tabular}
\end{table*}
\subsection{Does Combining Ecological and Visual Information Improve Recognition?}

We next evaluate whether context improves recognition combined with visual evidence. We report R@1 and R@5 under two candidate vocabularies: restricted vocabulary (RV), containing only taxa represented in each evaluation set, and full vocabulary (FV), containing all taxa represented in training. We compare against BioCLIP, BioCLIP~2, BioTrove-CLIP, BioCAP, and TaxaBind. We additionally train a species-specific neural prior adapted from \citet{macaodha2019presence}, using the capacity-matched MLP architecture (Section~\ref{ecological-taxonomic}) with a species-specific classification objective instead of contrastive alignment; details are provided in Supplementary \ref{app:neural-prior}. We evaluate the \emph{Neural Prior} independently and in combination with BioCLIP~2 vision-text logits. For BioCLIP, BioCAP, and BioCLIP~2, we use the standard OpenAI CLIP prompt-template ensemble, which outperformed encoding taxonomic names directly; prompt assembly did not improve our models, so we use taxonomic names directly. We additionally train an image--text-only version of our framework (\emph{Ours: Image--Text}) without ecological metadata. We omit BioTrove-CLIP results for amphibians and mammals as these groups were not represented in its training subset.

To separate multimodal alignment from adaptive fusion, we evaluate two variants. \emph{Ours: Ungated} jointly aligns ecological and visual representations with taxonomic text during Stage~2, without a learned fusion module. We combine the resulting embeddings using a fixed scalar fusion weight, shared across observations and embedding dimensions, selected by maximising validation R@1 over weights at 0.01 intervals. We apply the same selection procedure to TaxaBind. In contrast, \emph{Ours: Vector gate} learns observation-specific, dimension-wise fusion weights during Stage~3, with all encoders frozen. For each model, we report image, context/location, and fused retrieval where applicable. Table~\ref{tab:main_results} reports performance across all benchmarks under both RV and FV vocabularies.

\begin{table*}[t]
\centering
\scriptsize
\setlength{\tabcolsep}{2.5pt}

\caption{
R@1 and R@5 retrieval accuracy (\%) across evaluation benchmarks.
\textbf{RV} restricts candidate taxa to those represented in the corresponding
evaluation set, while \textbf{FV} considers all taxa represented during training.
Retrieval denotes the representation used as the query.
The neural prior follows a species-specific geographical-prior baseline, combined with
BioCLIP~2 image probabilities by an untuned product of scores.
The vector gate is trained separately after multimodal adaptation.
Best reported results within each retrieval group are shown in \textbf{bold};
-- indicates unavailable results.
}
\label{tab:main_results}

\resizebox{\textwidth}{!}{%
\begin{tabular}{lllcccccccccccccccc}
\toprule

Model
& Retrieval
& Fusion
& \multicolumn{2}{c}{Test (RV)}
& \multicolumn{2}{c}{Amphib. (RV)}
& \multicolumn{2}{c}{Birds (RV)}
& \multicolumn{2}{c}{Mammals (RV)}
& \multicolumn{2}{c}{Test (FV)}
& \multicolumn{2}{c}{Amphib. (FV)}
& \multicolumn{2}{c}{Birds (FV)}
& \multicolumn{2}{c}{Mammals (FV)}
\\

\cmidrule(lr){4-5}
\cmidrule(lr){6-7}
\cmidrule(lr){8-9}
\cmidrule(lr){10-11}
\cmidrule(lr){12-13}
\cmidrule(lr){14-15}
\cmidrule(lr){16-17}
\cmidrule(lr){18-19}

& & &
R@1 & R@5
& R@1 & R@5
& R@1 & R@5
& R@1 & R@5
& R@1 & R@5
& R@1 & R@5
& R@1 & R@5
& R@1 & R@5
\\

\midrule

BioTrove-CLIP
& Image
& --
& 27.87 & 42.27
& -- & --
& 19.24 & 33.13
& -- & --
& 23.19 & 35.79
& -- & --
& 18.76 & 32.41
& -- & -- \\

BioCLIP
& Image
& --
& 38.48 & 56.45
& 5.34 & 12.10
& 14.95 & 27.82
& 11.26 & 24.35
& 36.29 & 53.68
& 5.01 & 11.44
& 14.88 & 27.64
& 10.62 & 22.64 \\

BioCAP
& Image
& --
& 39.73 & 67.17
& 9.36 & 24.42
& 24.13 & 47.71
& 18.56 & 41.23
& 29.06 & 54.63
& 8.73 & 22.85
& 23.97 & 47.33
& 17.64 & 39.06 \\

TaxaBind
& Image
& --
& 43.29 & 64.62
& 8.43 & 20.70
& 21.72 & 41.01
& 15.98 & 35.47
& 38.75 & 59.27
& 7.98 & 19.73
& 21.62 & 40.73
& 15.20 & 33.57 \\

Ours: Ungated
& Image
& --
& 76.21 & 91.33
& 23.50 & 50.55
& 45.93 & 73.96
& 34.52 & 64.41
& 71.03 & 86.24
& 22.70 & 48.93
& 45.68 & 73.40
& 33.80 & 63.04 \\

BioCLIP~2
& Image
& --
& 75.79 & 91.51
& \textbf{28.15} & \textbf{57.35}
& \textbf{50.73} & \textbf{76.90}
& \textbf{37.24} & \textbf{67.02}
& 66.31 & 85.13
& \textbf{27.42} & \textbf{55.99}
& \textbf{50.49} & \textbf{76.58}
& \textbf{36.38} & \textbf{65.44} \\

Ours: Image--Text
& Image
& --
& \textbf{77.14} & \textbf{91.65}
& 25.86 & 53.00
& 48.13 & 75.11
& 35.00 & 64.95
& \textbf{71.75} & \textbf{86.70}
& 25.13 & 51.63
& 47.90 & 74.58
& 34.24 & 63.55 \\

\midrule

TaxaBind
& Location
& --
& 0.19 & 0.67
& 1.21 & 4.10
& 0.45 & 1.60
& 1.89 & 5.78
& 0.083 & 0.27
& 0.14 & 0.57
& 0.19 & 0.67
& 0.26 & 0.68 \\

Neural Prior
& Context
& --
& 0.71 & 2.98
& 4.86 & 19.42
& 1.05 & 3.95
& 4.93 & 17.08
& 0.60 & 2.54
& 0.67 & 2.18
& 0.37 & 1.53
& 0.49 & 2.06 \\

Ours: Ungated
& Context
& --
& \textbf{3.06} & \textbf{9.34}
& \textbf{10.60} & \textbf{30.24}
& \textbf{5.11} & \textbf{16.24}
& \textbf{14.77} & \textbf{36.90}
& \textbf{1.95} & \textbf{5.89}
& \textbf{2.75} & \textbf{9.11}
& \textbf{2.65} & \textbf{8.32}
& \textbf{4.38} & \textbf{12.10} \\

\midrule

TaxaBind
& Fused
& Selected (0.85)
& 45.71 & 67.70
& 10.41 & 24.86
& 25.22 & 46.13
& 19.00 & 40.51
& 40.51 & 61.87
& 9.88 & 23.63
& 25.09 & 45.81
& 18.08 & 38.07 \\

Neural Prior + BioCLIP~2 
& Fused
& Fixed Product
& \textbf{83.76} & \textbf{94.94}
& 45.88 & 72.41
& 63.49 & 83.45
& 54.43 & 78.32
& \textbf{79.85} & \textbf{92.73}
& 45.22 & 71.19
& 63.30 & 83.21
& 53.28 & 76.60 \\

Ours: Ungated
& Fused
& Selected (0.75)
& 83.68 & 94.81
& 45.82 & 77.59
& 65.31 & 87.61
& 56.28 & 83.32
& 78.49 & 91.42
& 44.67 & 75.69
& 64.85 & 86.86
& 55.15 & 81.59 \\

Ours: Vector gate
& Fused
& Learned 
& 83.36 & 94.58
& \textbf{47.96} & \textbf{79.41}
& \textbf{66.29} & \textbf{87.94}
& \textbf{57.90} & \textbf{84.39}
& 77.86 & 91.01
& \textbf{46.79} & \textbf{77.58}
& \textbf{65.86} & \textbf{87.24}
& \textbf{56.74} & \textbf{82.48} \\

\bottomrule
\end{tabular}
}
\end{table*}

Across both candidate vocabularies, ecological context substantially improves accuracy (Table~\ref{tab:main_results}). Relative to the strongest image-only baseline on each benchmark, our best fused model improves R@1 by 6.54pp on the random test set under RV, compared with 19.81pp, 15.56pp, and 20.66pp on the amphibian, bird, and mammal biodiversity-weighted benchmarks, respectively. Similar improvements are observed under FV, with gains of 6.74, 19.37, 15.37, and 20.36 pp. These larger gains suggest that ecological context is particularly informative on the biodiversity-weighted evaluation distributions.

Contextual information alone remains considerably less discriminative than visual evidence, yet its combination with visual representations yields substantial improvements. Our ecological encoder also outperforms both the TaxaBind location encoder and the species-specific neural prior in context-only retrieval across all benchmarks. Under RV, it achieves 3.06\% R@1 on the random test set, compared with 0.71\% for the neural prior, with larger absolute differences on the biodiversity-weighted benchmarks. 

\emph{Neural Prior} provides a strong baseline, achieving the highest R@1 on the random test set when combined with BioCLIP~2 (83.76\% RV and 79.85\% FV). However, our vector gate outperforms this across all three biodiversity-weighted benchmarks under both candidate vocabularies. Relative to the neural-prior fusion, it improves R@1 by 2.08, 2.80, and 3.47 percentage points for amphibians, birds, and mammals under RV, and by 1.57, 2.56, and 3.46 points under FV. This highlights that there are differences in the relative effectiveness of each approach across different evaluation distributions.

The validation-selected global fusion weight and the learned sample-specific gate perform strongly.  Fixed fusion performs better on the random test set, achieving 83.68\% R@1 under RV compared with 83.36\% for the vector gate. However, the vector gate consistently improves upon fixed fusion across the three biodiversity-weighted benchmarks under both RV and FV. This suggests that while our fusion is beneficial, its advantages also are not uniform across evaluation distributions.

\subsection{At What Latitudes Does Ecological Context Provide the Greatest Benefit?}

Species diversity and observation effort vary substantially with latitude, motivating our evaluation of whether model performance is uniform geographically. We group observations into \(2^\circ\) latitude bins and compute R@1 for BioCLIP, BioCLIP~2, \emph{Ours: Image--Text}, the image representation from \emph{Ours: Vector gate}, and the fused representation from \emph{Ours: Vector gate}. We fit smooth spline curves to the resulting binned accuracies. Figure~\ref{fig:main}(a) shows model performance as a function of latitude; a plot without these splines is also available (Supplementary \ref{app:latitudes}).

The benefit of ecological context is largest at lower and southern latitudes, where the fused model exhibits the greatest improvement over image-only recognition. These regions are also more sparsely represented in our occurrence data, suggesting that ecological context may be particularly valuable where visual training coverage is limited. One possible explanation is that denser sampling at northern latitudes provides stronger visual supervision, reducing the additional benefit of ecological context.

\subsection{Does Ecological Structure Emerge in the Learned Representation?}

\begin{figure}
    \centering
    \includegraphics[width=\linewidth]{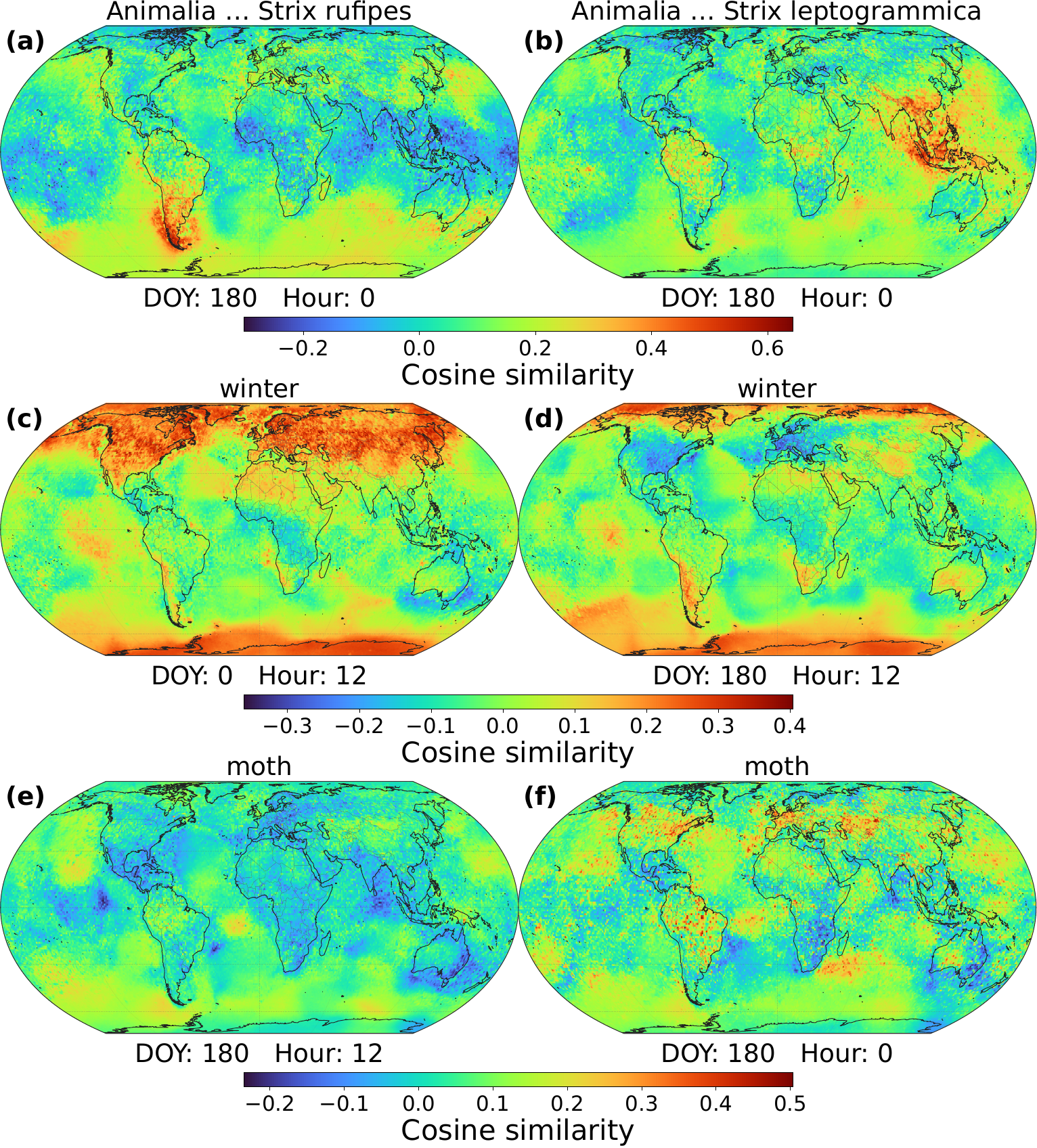}
    \caption{\textbf{Cosine similarity between context embeddings and selected text embeddings across space and time.} \textbf{(a--b)} Full taxonomic names of \textbf{(a)} \textit{Strix rufipes} and \textbf{(b)} \textit{Strix leptogrammica}; \textbf{(c--d)}   ``winter'' in \textbf{(c)} January and \textbf{(d)} June; and \textbf{(e--f)} ``moth'' at \textbf{(e)} midday and \textbf{(f)} midnight.}
    \label{fig:emergent}
\end{figure}

We qualitatively examine the ecological representation by computing cosine similarity between context embeddings sampled across space and time and selected text embeddings (Figure ~\ref{fig:emergent}). For the owl genus \emph{Strix}, high-similarity regions broadly resemble its geographic distribution; additional examples and reference range maps are provided in Supplementary~\ref{app:further}. Structure emerges for concepts not used as explicit ecological supervision. Similarity to ``winter'' shifts from the Northern Hemisphere near the beginning of the year to the Southern Hemisphere approximately six months later. Temporal structure is visible: similarity to ``moth'' is higher at night than day. This provides evidence that taxonomic supervision can capture broader spatial, seasonal, and diel structure within the shared semantic space.

\section{Discussion and Conclusion}

We demonstrate how readily available ecological metadata can be integrated into the taxonomic semantic space of a biological vision--language model to improve recognition at scale. Using more than 50 million image--taxonomy--context observations, we learn representations of geographical, seasonal, and diel information that can be combined with visual evidence through a shared retrieval framework. Our results demonstrate the potential of exploiting routinely available ecological metadata to improve biological recognition without increasing the capacity of the visual encoder.

Importantly, these improvements are not uniform across evaluation distributions. We observe substantially larger gains on our biodiversity-weighted benchmarks than on the conventional test set, with improvements also concentrated at lower and southern latitudes. These findings are particularly relevant given the geographical mismatch between biodiversity richness and observation effort. As biological foundation models are increasingly applied in biology \citep{pahuja2026automatic,vendrow2024inquire} and ecological monitoring \citep{gardiner2025bridging,vyskocil2025zeroshot}, improving performance under distributions that place greater emphasis on biodiversity-rich regions is an important objective. Conventional evaluation distributions may understate the benefits of evaluation under alternative sampling distributions that emphasise biodiversity-rich regions.

As biodiversity repositories such as GBIF continue to grow in observational scale and taxonomic coverage \citep{gbifdatatrends}, methods that can exploit heterogeneous sources of biological information will become increasingly important. Our approach provides a flexible text-based retrieval interface for large and expanding taxonomic vocabularies while retaining compatibility with a pretrained visual encoder. Although the established neural prior achieves higher accuracy on our standard test set, it requires a species-specific classification head with substantially more trainable parameters (Supplementary~\ref{sec:sizes}). In contrast, our approach represents candidate taxa through their text embeddings, avoiding the need to learn additional output parameters as the taxonomic vocabulary expands.

Several limitations remain. Our evaluations do not establish generalisation to unseen geographical regions or taxa. Furthermore, occurrence records are subject to geographical and taxonomic sampling biases, and the absence of an observation does not imply species absence, which is not modelled here. Our ecological embeddings should therefore not be interpreted as calibrated representations of species presence. The method and dataset introduced here provide a base for future work addressing these limitations.

\section*{LLM Usage Statement}
\subsection*{AI use statement}

Generative AI tools were used to assist with writing and editing the manuscript, retrieval of related literature, and research execution, including writing, debugging, and refining software code. Literature and citations identified with AI assistance were checked against the original sources before inclusion. All AI-assisted text was reviewed and edited by the authors, and AI-assisted code was inspected and tested for correctness before use. The authors made the final decisions regarding the methodology, experiments, analysis, and interpretation of results, verified the reported results and scientific claims, and take responsibility for the final content of the paper and associated artifacts.

{\small
\bibliographystyle{ieeenat_fullname}
\bibliography{main}

@article{hamilton2024combining,
  title={Combining observational data and language for species range estimation},
  author={Hamilton, Max and Lange, Christian and Cole, Elijah and Shepard, Alexander and Heinrich, Samuel and Mac Aodha, Oisin and Van Horn, Grant and Maji, Subhransu},
  journal={Advances in Neural Information Processing Systems},
  volume={37},
  pages={17719--17742},
  year={2024}
}

@article{shinoda2026biovita,
  title={BioVITA: Biological Dataset, Model, and Benchmark for Visual-Textual-Acoustic Alignment},
  author={Shinoda, Risa and Shiohara, Kaede and Inoue, Nakamasa and Saito, Kuniaki and Santo, Hiroaki and Okura, Fumio},
  journal={arXiv preprint arXiv:2603.23883},
  year={2026}
}

@article{sastry2023ld,
  title={Ld-sdm: Language-driven hierarchical species distribution modeling},
  author={Sastry, Srikumar and Xing, Xin and Dhakal, Aayush and Khanal, Subash and Ahmad, Adeel and Jacobs, Nathan},
  journal={arXiv preprint arXiv:2312.08334},
  year={2023}
}

@inproceedings{lawrence2026realbirdid,
  title={RealBirdID: Benchmarking Bird Species Identification in the Era of MLLMs},
  author={Lawrence, Logan and Saha, Oindrila and Daroya, Rangel and Chasmai, Mustafa and Liu, Wuao and Hamilton, Max and Sun, Aaron and Jeong, Seoyun and Delattre, Fabien and Maji, Subhransu and others},
  booktitle={Proceedings of the IEEE/CVF Conference on Computer Vision and Pattern Recognition},
  pages={2445--2456},
  year={2026}
}

@article{manolache2026crypticbio,
  title={Crypticbio: A large multimodal dataset for visually confusing species},
  author={Manolache, Georgiana and Schouten, Gerard and Vanschoren, Joaquin},
  journal={Advances in Neural Information Processing Systems},
  volume={38},
  year={2026}
}

@article{gharaee2024bioscan,
  title={BIOSCAN-5M: A multimodal dataset for insect biodiversity},
  author={Gharaee, Zahra and Lowe, Scott C and Gong, ZeMing and Arias, Pablo M and Pellegrino, Nicholas and Wang, Austin T and Haurum, Joakim B and Zarubiieva, Iuliia and Kari, Lila and Steinke, Dirk and others},
  journal={Advances in Neural Information Processing Systems},
  volume={37},
  pages={36285--36313},
  year={2024}
}

@inproceedings{stevens2024bioclip,
  title     = {BioCLIP: A Vision Foundation Model for the Tree of Life},
  author    = {Stevens, Samuel and Wu, Jiaman and Thompson, Matthew J. and
               Campolongo, Elizabeth G. and Song, Chan Hee and Carlyn, David Edward and
               Dong, Li and Dahdul, Wasila M. and Stewart, Charles and
               Berger-Wolf, Tanya and Chao, Wei-Lun and Su, Yu},
  booktitle = {Proceedings of the IEEE/CVF Conference on Computer Vision and Pattern Recognition},
  year      = {2024}
}

@article{oord2018cpc,
  title   = {Representation Learning with Contrastive Predictive Coding},
  author  = {van den Oord, Aaron and Li, Yazhe and Vinyals, Oriol},
  journal = {arXiv preprint arXiv:1807.03748},
  year    = {2018}
}

@inproceedings{gu2025bioclip2,
  title     = {BioCLIP 2: Emergent Properties from Scaling Hierarchical Contrastive Learning},
  author    = {Gu, Jianyang and Stevens, Samuel and Campolongo, Elizabeth G. and
               Thompson, Matthew J. and Zhang, Net and Wu, Jiaman and
               Kopanev, Andrei and Mai, Zheda and White, Alexander E. and
               Balhoff, James and Dahdul, Wasila M. and Rubenstein, Daniel and
               Lapp, Hilmar and Berger-Wolf, Tanya and Chao, Wei-Lun and Su, Yu},
  booktitle = {Advances in Neural Information Processing Systems},
  year      = {2025}
}

@inproceedings{gardiner2025bridging,
  author    = {Gardiner, Ross J. and Mougeot, Guillaume and Rowlands, Sareh and Simmons, Benno I. and Helsing, Flemming and H{\o}ye, Toke Thomas},
  title     = {Bridging Domain Gaps for Fine-Grained Moth Classification Through Expert-Informed Adaptation and Foundation Model Priors},
  booktitle = {Proceedings of the IEEE/CVF International Conference on Computer Vision (ICCV) Workshops},
  month     = {October},
  year      = {2025},
  pages     = {5169--5174}
}

@inproceedings{vyskocil2025zeroshot,
  author    = {Vysko{\v{c}}il, Ji{\v{r}}{\'i} and Picek, Luk{\'a}{\v{s}}},
  title     = {Towards Zero-Shot Camera Trap Image Categorization},
  booktitle = {Computer Vision -- ECCV 2024 Workshops},
  series    = {Lecture Notes in Computer Science},
  volume    = {15624},
  pages     = {37--53},
  publisher = {Springer},
  year      = {2025},
  doi       = {10.1007/978-3-031-92387-6_3}
}

@inproceedings{pahuja2026automatic,
  title     = {Automatic Image-Level Morphological Trait Annotation for Organismal Images},
  author    = {Pahuja, Vardaan and Stevens, Samuel and East, Alyson and Record, Sydne and Su, Yu},
  booktitle = {The Fourteenth International Conference on Learning Representations},
  year      = {2026},
  url       = {https://openreview.net/forum?id=oFRbiaib5Q}
}

@article{rohde1992latitudinal,
  author  = {Rohde, Klaus},
  title   = {Latitudinal Gradients in Species Diversity: The Search for the Primary Cause},
  journal = {Oikos},
  volume  = {65},
  number  = {3},
  pages   = {514--527},
  year    = {1992},
  doi     = {10.2307/3545569}
}

@article{beck2014spatial,
  author  = {Beck, Jan and B{\"o}ller, Marianne and Erhardt, Andreas and Schwanghart, Wolfgang},
  title   = {Spatial bias in the {GBIF} database and its effect on modeling species' geographic distributions},
  journal = {Ecological Informatics},
  volume  = {19},
  pages   = {10--15},
  year    = {2014},
  doi     = {10.1016/j.ecoinf.2013.11.002}
}

@article{meyer2016range,
  author  = {Meyer, Carsten and Jetz, Walter and Guralnick, Robert P. and Fritz, Susanne A. and Kreft, Holger},
  title   = {Range geometry and socio-economics dominate species-level biases in occurrence information},
  journal = {Global Ecology and Biogeography},
  volume  = {25},
  number  = {10},
  pages   = {1181--1193},
  year    = {2016},
  doi     = {10.1111/geb.12483}
}

@book{alderfer2007national,
  title={National Geographic Birding Essentials: All the Tools, Techniques, and Tips You Need to Begin and Become a Better Birder},
  author={Alderfer, Jonathan K and Dunn, Jon Lloyd},
  year={2007},
  publisher={National Geographic Books}
}

@article{terry2020naturalist,
  author  = {Terry, J. Christopher D. and Roy, Helen E. and August, Tom A.},
  title   = {Thinking like a Naturalist: Enhancing Computer Vision of Citizen Science Images by Harnessing Contextual Data},
  journal = {Methods in Ecology and Evolution},
  volume  = {11},
  number  = {2},
  pages   = {303--315},
  year    = {2020},
  doi     = {10.1111/2041-210X.13335}
}

@inproceedings{sastry2025taxabind,
  author    = {Sastry, Srikumar and Khanal, Subash and Dhakal, Aayush and Ahmad, Adeel and Jacobs, Nathan},
  title     = {TaxaBind: A Unified Embedding Space for Ecological Applications},
  booktitle = {Proceedings of the IEEE/CVF Winter Conference on Applications of Computer Vision},
  pages     = {1765--1774},
  year      = {2025}
}

@inproceedings{gong2025clibd,
  author    = {Gong, ZeMing and Wang, Austin T. and Huo, Xiaoliang and Haurum, Joakim Bruslund and Lowe, Scott C. and Taylor, Graham W. and Chang, Angel X.},
  title     = {CLIBD: Bridging Vision and Genomics for Biodiversity Monitoring at Scale},
  booktitle = {International Conference on Learning Representations},
  year      = {2025}
}

@article{klemmer2025satclip,
  author  = {Klemmer, Konstantin and Rolf, Esther and Robinson, Caleb and Mackey, Lester and Ru{\ss}wurm, Marc},
  title   = {SatCLIP: Global, General-Purpose Location Embeddings with Satellite Imagery},
  journal = {Proceedings of the AAAI Conference on Artificial Intelligence},
  volume  = {39},
  number  = {4},
  pages   = {4347--4355},
  year    = {2025},
  doi     = {10.1609/aaai.v39i4.32457}
}

@misc{gbifdatatrends,
  author       = {{Global Biodiversity Information Facility}},
  title        = {Global Data Trends},
  howpublished = {\url{https://www.gbif.org/analytics/global}},
  year         = {2026},
  note         = {Accessed 25 September 2026}
}

@inproceedings{vanhorn2021benchmarking,
  author    = {Van Horn, Grant and Cole, Elijah and Beery, Sara and Wilber, Kimberly and Belongie, Serge and Mac Aodha, Oisin},
  title     = {Benchmarking Representation Learning for Natural World Image Collections},
  booktitle = {Proceedings of the IEEE/CVF Conference on Computer Vision and Pattern Recognition},
  pages     = {12884--12893},
  year      = {2021}
}

@inproceedings{nguyen2024insectfoundation,
  author    = {Nguyen, Hoang-Quan and Truong, Thanh-Dat and Nguyen, Xuan Bac and Dowling, Ashley and Li, Xin and Luu, Khoa},
  title     = {Insect-Foundation: A Foundation Model and Large-scale 1M Dataset for Visual Insect Understanding},
  booktitle = {Proceedings of the IEEE/CVF Conference on Computer Vision and Pattern Recognition (CVPR)},
  pages     = {21945--21955},
  year      = {2024}
}

@inproceedings{yang2024biotrove,
  title     = {BioTrove: A Large Curated Image Dataset Enabling AI for Biodiversity},
  author    = {Yang, Chih-Hsuan and Feuer, Benjamin and Jubery, Zaki and Deng, Zi K. and Nakkab, Andre and Hasan, Md Zahid and Chiranjeevi, Shivani and Marshall, Kelly and Baishnab, Nirmal and Singh, Asheesh K. and Singh, Arti and Sarkar, Soumik and Merchant, Nirav and Hegde, Chinmay and Ganapathysubramanian, Baskar},
  booktitle = {Thirty-Eighth Conference on Neural Information Processing Systems Datasets and Benchmarks Track},
  year      = {2024},
  url       = {https://openreview.net/forum?id=DFDCtGQs7S}
}

@inproceedings{radford2021clip,
  title     = {Learning Transferable Visual Models From Natural Language Supervision},
  author    = {Radford, Alec and Kim, Jong Wook and Hallacy, Chris and Ramesh, Aditya
               and Goh, Gabriel and Agarwal, Sandhini and Sastry, Girish and
               Askell, Amanda and Mishkin, Pamela and Clark, Jack and
               Krueger, Gretchen and Sutskever, Ilya},
  booktitle = {Proceedings of the 38th International Conference on Machine Learning},
  pages     = {8748--8763},
  volume    = {139},
  series    = {Proceedings of Machine Learning Research},
  year      = {2021},
  publisher = {PMLR}
}

@inproceedings{girdhar2023imagebind,
  title     = {ImageBind: One Embedding Space To Bind Them All},
  author    = {Girdhar, Rohit and El-Nouby, Alaaeldin and Liu, Zhuang and
               Singh, Mannat and Alwala, Kalyan Vasudev and Joulin, Armand
               and Misra, Ishan},
  booktitle = {Proceedings of the IEEE/CVF Conference on Computer Vision and Pattern Recognition},
  pages     = {15180--15190},
  year      = {2023}
}

@inproceedings{cepeda2023geoclip,
  title     = {{GeoCLIP}: Clip-Inspired Alignment between Locations and Images for Effective Worldwide Geo-localization},
  author    = {Cepeda, Vicente Vivanco and Nayak, Gaurav Kumar and Shah, Mubarak},
  booktitle = {Advances in Neural Information Processing Systems},
  volume    = {36},
  year      = {2023}
}

@inproceedings{berg2014birdsnap,
  author    = {Berg, Thomas and Liu, Jiongxin and Lee, Seung Woo and Alexander, Michelle L. and Jacobs, David W. and Belhumeur, Peter N.},
  title     = {Birdsnap: Large-Scale Fine-Grained Visual Categorization of Birds},
  booktitle = {Proceedings of the IEEE Conference on Computer Vision and Pattern Recognition},
  pages     = {2011--2018},
  year      = {2014},
  doi       = {10.1109/CVPR.2014.259}
}

@inproceedings{macaodha2019presence,
  author    = {Mac Aodha, Oisin and Cole, Elijah and Perona, Pietro},
  title     = {Presence-Only Geographical Priors for Fine-Grained Image Classification},
  booktitle = {Proceedings of the IEEE/CVF International Conference on Computer Vision},
  pages     = {9596--9606},
  year      = {2019}
}

@inproceedings{chu2019geoaware,
  author    = {Chu, Grace and Potetz, Brian and Wang, Weijun and Howard, Andrew and Song, Yang and Brucher, Fernando and Leung, Thomas and Adam, Hartwig},
  title     = {Geo-Aware Networks for Fine-Grained Recognition},
  booktitle = {Proceedings of the IEEE/CVF International Conference on Computer Vision Workshops},
  year      = {2019}
}

@inproceedings{cole2023sinr,
  title     = {Spatial Implicit Neural Representations for Global-Scale Species Mapping},
  author    = {Cole, Elijah and Van Horn, Grant and Lange, Christian and Shepard, Alexander and Leary, Patrick and Perona, Pietro and Loarie, Scott and Mac Aodha, Oisin},
  booktitle = {Proceedings of the 40th International Conference on Machine Learning},
  pages     = {6320--6342},
  volume    = {202},
  series    = {Proceedings of Machine Learning Research},
  year      = {2023},
  publisher = {PMLR}
}

@inproceedings{vendrow2024inquire,
  author    = {Vendrow, Edward and Pantazis, Omiros and Shepard, Alexander and Brostow, Gabriel and Jones, Kate E. and Mac Aodha, Oisin and Beery, Sara and Van Horn, Grant},
  title     = {{INQUIRE}: A Natural World Text-to-Image Retrieval Benchmark},
  booktitle = {Advances in Neural Information Processing Systems},
  volume    = {37},
  year      = {2024},
  doi       = {10.52202/079017-4018}
}

@inproceedings{woo2025paca,
  title     = {{PaCA}: Partial Connection Adaptation for Efficient Fine-Tuning},
  author    = {Woo, Sunghyeon and Namkung, Sol and Lee, Sunwoo and Jeong, Inho and Kim, Beomseok and Jeon, Dongsuk},
  booktitle = {International Conference on Learning Representations},
  year      = {2025}
}

@inproceedings{rahimi2007random,
  title     = {Random Features for Large-Scale Kernel Machines},
  author    = {Rahimi, Ali and Recht, Benjamin},
  booktitle = {Advances in Neural Information Processing Systems},
  volume    = {20},
  pages     = {1177--1184},
  year      = {2007}
}

@article{boakes2010distorted,
  title   = {Distorted Views of Biodiversity: Spatial and Temporal Bias in Species Occurrence Data},
  author  = {Boakes, Elizabeth H. and McGowan, Philip J. K.
             and Fuller, Richard A. and Chang-qing, Ding and Clark, Natalie E.
             and O'Connor, Kim and Mace, Georgina M.},
  journal = {PLoS Biology},
  volume  = {8},
  number  = {6},
  pages   = {e1000385},
  year    = {2010},
  doi     = {10.1371/journal.pbio.1000385}
}

@article{savric2019equalearth,
  title   = {The Equal Earth Map Projection},
  author  = {{\v{S}}avri{\v{c}}, Bojan and Patterson, Tom and Jenny, Bernhard},
  journal = {International Journal of Geographical Information Science},
  volume  = {33},
  number  = {3},
  pages   = {454--465},
  year    = {2019},
  doi     = {10.1080/13658816.2018.1504949}
}

@article{oquab2024dinov2,
  title   = {{DINOv2}: Learning Robust Visual Features without Supervision},
  author  = {Oquab, Maxime and Darcet, Timoth{\'e}e and Moutakanni, Th{\'e}o
             and Vo, Huy V. and Szafraniec, Marc and Khalidov, Vasil
             and Fernandez, Pierre and Haziza, Daniel and Massa, Francisco
             and El-Nouby, Alaaeldin and Assran, Mido and Ballas, Nicolas
             and Galuba, Wojciech and Howes, Russell and Huang, Po-Yao
             and Li, Shang-Wen and Misra, Ishan and Rabbat, Michael
             and Sharma, Vasu and Synnaeve, Gabriel and Xu, Hu
             and J{\'e}gou, Herv{\'e} and Mairal, Julien
             and Labatut, Patrick and Joulin, Armand and Bojanowski, Piotr},
  journal = {Transactions on Machine Learning Research},
  year    = {2024}
}

@article{jenkins2013global,
  author  = {Jenkins, Clinton N. and Pimm, Stuart L. and Joppa, Lucas N.},
  title   = {Global Patterns of Terrestrial Vertebrate Diversity and Conservation},
  journal = {Proceedings of the National Academy of Sciences},
  volume  = {110},
  number  = {28},
  pages   = {E2602--E2610},
  year    = {2013},
  doi     = {10.1073/pnas.1302251110}
}

@article{pimm2014biodiversity,
  author  = {Pimm, Stuart L. and Jenkins, Clinton N. and Abell, Robin and
             Brooks, Thomas M. and Gittleman, John L. and Joppa, Lucas N. and
             Raven, Peter H. and Roberts, Callum M. and Sexton, Joseph O.},
  title   = {The Biodiversity of Species and Their Rates of Extinction,
             Distribution, and Protection},
  journal = {Science},
  volume  = {344},
  number  = {6187},
  pages   = {1246752},
  year    = {2014},
  doi     = {10.1126/science.1246752}
}

@misc{iucn2018redlist,
  author       = {{IUCN}},
  title        = {The {IUCN} Red List of Threatened Species},
  year         = {2018},
  note         = {Version 2018-1},
  howpublished = {\url{https://www.iucnredlist.org}}
}

@misc{birdlife2018distribution,
  author       = {{BirdLife International and Handbook of the Birds of the World}},
  title        = {Bird Species Distribution Maps of the World},
  year         = {2018},
  note         = {Version 7.0},
  howpublished = {\url{https://datazone.birdlife.org/species/requestdis}}
}

@article{Sierra2025DivShift,
  author  = {Sierra, Elena and Gillespie, Lauren E. and Soltani, Salim and Exposito-Alonso, Moises and Kattenborn, Teja},
  title   = {DivShift: Exploring Domain-Specific Distribution Shifts in Large-Scale, Volunteer-Collected Biodiversity Datasets},
  journal = {Proceedings of the AAAI Conference on Artificial Intelligence},
  volume  = {39},
  number  = {27},
  pages   = {28386--28396},
  year    = {2025},
  doi     = {10.1609/aaai.v39i27.35060}
}

@inproceedings{chen2020simclr,
  title     = {A Simple Framework for Contrastive Learning of Visual Representations},
  author    = {Chen, Ting and Kornblith, Simon and Norouzi, Mohammad and Hinton, Geoffrey},
  booktitle = {Proceedings of the 37th International Conference on Machine Learning},
  pages     = {1597--1607},
  volume    = {119},
  series    = {Proceedings of Machine Learning Research},
  year      = {2020},
  publisher = {PMLR}
}
}

\clearpage
\maketitlesupplementary
\section{Appendix}

\subsection{Construction of the biodiversity richness map}
\label{app:biodiversity-map}

To provide a reference for the geographic distribution of  biodiversity, we constructed the species-richness map shown in Fig.~\ref{fig:main}\textbf{(c)} from the global biodiversity layers released by \url{BiodiversityMapping.org} \citep{jenkins2013global,pimm2014biodiversity,birdlife2018distribution,iucn2018redlist}. We used the 10~km $\times$ 10~km terrestrial species-richness rasters for birds, mammals, and amphibians. These maps are derived from digital species-range maps from BirdLife International for birds and the IUCN for mammals and amphibians, and represent native, extant species. Species richness in the source data is range-map based rather than observation based. A species is counted as present in a grid cell if any part of its mapped geographic range overlaps that cell. 

The three taxonomic rasters have the same 10~km spatial resolution and projection. We therefore constructed a common grid spanning the union of the three rasters and aligned each to this grid without changing its native resolution. For each grid cell, combined richness was computed as a sum of the corresponding cells for the three rasters. If one taxonomic group contained no mapped value for a cell while at least one of the other groups contained valid data, the missing contribution was treated as zero. Cells without valid data in all three source rasters are assigned zero-values.

The resulting map therefore represents the summed mapped richness of birds, mammals, and amphibians and is intended as a broad reference for the global concentration of terrestrial vertebrate biodiversity. Since it is constructed from expert-derived geographic range polygons, it does not represent species abundance, sampling intensity, detectability, or guaranteed local occurrence within each range, modelling all of which remain challenging problems in biodiversity monitoring. In addition to visualisation, we use these richness maps when constructing biodiversity-weighted test sets for amphibians, birds, and mammals. This is described in Appendix \ref{app:dataset}.
\subsection{Loss Function}
\label{app:loss}

Following TaxaBind~\cite{sastry2025taxabind}, we employ a symmetric multi-positive contrastive objective. This is important because a minibatch may contain multiple independent observations of the same taxa; under a standard paired InfoNCE objective, these would otherwise be incorrectly treated as negatives.

Let \(z_i^{(a)}\) and \(z_j^{(b)}\) denote embeddings from modalities \(a\) and \(b\). After \(L_2\)-normalisation, we define their temperature-scaled similarity as

\begin{equation}
s_{ij}^{(a,b)}
=
\frac{
{z_i^{(a)}}^\top z_j^{(b)}
}{
\tau
},
\end{equation}

where \(\tau\) is the temperature parameter. For anchor \(i\), the positive set is therefore

\begin{equation}
P(i)
= 
j : y_j 
= 
y_i 
\end{equation}

where \(y_i\) denotes its taxonomic label. The directional loss from modality \(a\) to modality \(b\) is

\begin{equation}
\mathcal{L}_{a\rightarrow b}
=
-\frac{1}{B}
\sum_{i=1}^{B}
\log
\frac{
\sum_{j\in P(i)}
\exp\left(s_{ij}^{(a,b)}\right)
}{
\sum_{n=1}^{B}
\exp\left(s_{in}^{(a,b)}\right)
},
\end{equation}

where \(B\) is the size of the minibatch. The numerator aggregates all observations from the same taxa as valid positives rather than selecting only the paired instance.

We apply the loss symmetrically,

\begin{equation}
\mathcal{L}_{a,b}
=
\frac{1}{2}
\left(
\mathcal{L}_{a\rightarrow b}
+
\mathcal{L}_{b\rightarrow a}
\right).
\end{equation}

During Stage~1, we optimise the ecological--text objective
$\mathcal{L}(e,q)$. During Stage~2, we jointly optimise
$\mathcal{L}(e,q)+\mathcal{L}(v,q)$, while keeping the visual
encoder frozen. Finally, during Stage~3, all three encoders
are frozen and only the gating network is optimised using
$\mathcal{L}(f,q)$.

\subsection{Dataset}
\label{app:dataset}

To construct our dataset, we began with 156,771,264 GBIF occurrence records. A GBIF occurrence corresponds to a recorded observation of an organism at a particular place and time and may be associated with multiple images from the same observation event. We therefore perform dataset partitioning at the occurrence level, ensuring that correlated images from the same occurrence cannot be split across training and evaluation sets.

The dataset was downloaded on 30 July 2025 using the following filters: basis of record restricted to ``Machine observation'' and ``Human observation''; datasets restricted to iNaturalist Research-grade Observations, Observation.org, Pl@ntNet observations, NABU|naturgucker, the Norwegian Species Observation Service, Taiwan Moth Occurrence Data Collected From Social Network, Species recordings from the Danish National Portal Arter.dk, the Danish Mycological Society fungal records database, and Earth Guardians Weekly Feed; \texttt{hasCoordinate = Yes}; \texttt{hasGeospatialIssue = No}; \texttt{isInCluster = No}; media type restricted to \emph{StillImage}; and occurrence status restricted to \emph{Present}. We exclude contributions from xeno-canto because their still-image records contain spectrograms rather than photographs of organisms. A DOI for the base dataset is available: REDACTED FOR REVIEW.

We then develop and apply a series of filtering and downsampling steps to reduce sampling imbalance and obtain a tractable training corpus. First, occurrence records are randomly shuffled and records without any taxonomic annotation are removed. Incomplete taxonomic hierarchies are permitted, but each retained occurrence must contain at least one taxonomic label.

We next partition occurrences into $1^{\circ}\times1^{\circ}$ latitude--longitude cells and randomly subsample cells containing more than 10,000 occurrences, retaining at most 10,000 per cell. This reduces the dominance of heavily sampled geographic regions and limits the extent to which the ecological encoder can exploit highly concentrated observation patterns. This step reduces the dataset substantially.

\begin{figure}[!htp]
    \centering

    \begin{minipage}{\linewidth}
        \centering
        \includegraphics[width=0.85\linewidth]{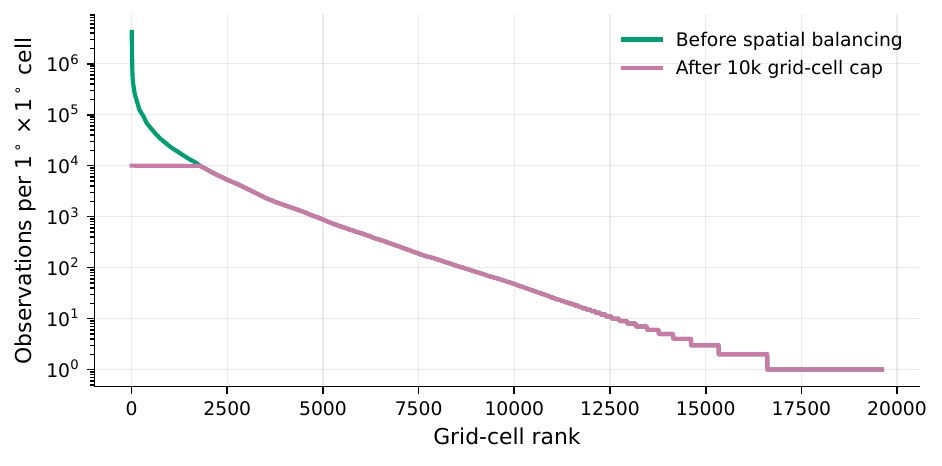}
    \end{minipage}

    \vspace{0.5cm}

    \begin{minipage}{\linewidth}
        \centering
        \includegraphics[width=0.85\linewidth]{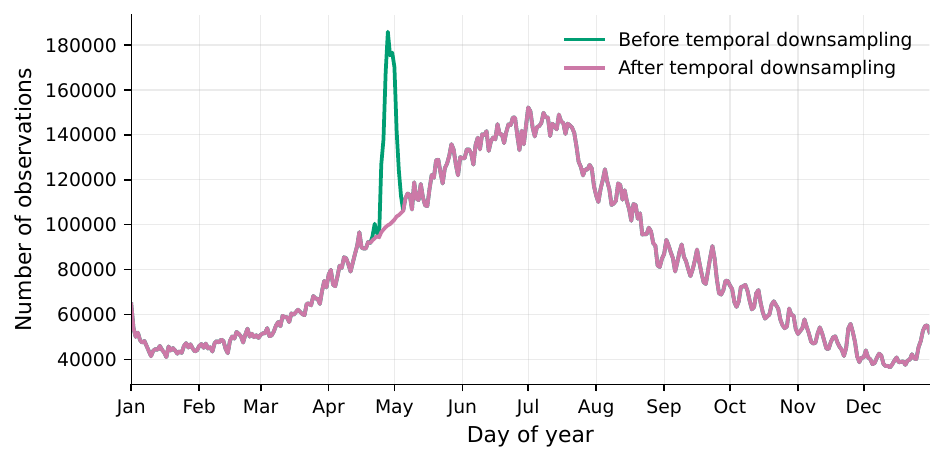}
    \end{minipage}

    \caption{
        Distributional effects of spatial and temporal downsampling.
        \textbf{Top:} Rank--abundance distribution of observations across $1^\circ \times 1^\circ$ geographic grid cells before and after spatial balancing.
        \textbf{Bottom:} Distribution of observations across day of year before and after temporal downsampling.
    }
    \label{fig:spatiotemporal_downsampling}
\end{figure}

We additionally observe a pronounced spike in the day-of-year distribution during the final week of April, coinciding with concentrated community-science recording activity such as the City Nature Challenge~\citep{Sierra2025DivShift}. Because day of year is provided directly to the ecological encoder, such an event-specific sampling spike could provide an unintended shortcut. We therefore estimate a smooth baseline from the surrounding day-of-year distribution and stochastically downsample observations within the affected period toward this expected baseline. The distributions before and after correction are shown in Figure~\ref{fig:spatiotemporal_downsampling}.

We subsequently remove taxonomic labels represented by six or fewer retained occurrences, ensuring a minimum level of support after geographic downsampling. Applying this criterion after spatial balancing prevents taxa that were sufficiently represented in the original corpus but largely removed during downsampling from entering the final dataset with very few observations. The distributions before and after this step are shown by Figure~\ref{fig:spatiotemporal_downsampling}. 

Finally, we cross-reference the GBIF occurrence identifiers of all remaining records against TreeOfLife-200M (ToL-200M), which forms part of the BioCLIP~2 pretraining data. We identify 17,803,090 occurrences that overlap with ToL-200M. Overlapping occurrences are retained for training, where they provide valid ecological supervision, but are excluded from all validation and test partitions to prevent evaluation on occurrences previously encountered by the BioCLIP~2 visual backbone. Held-out partitions are constructed exclusively from the non-overlapping subset.

\paragraph{Validation set.}
From the non-ToL-200M portion of the corpus, we randomly sample a held-out validation partition before occurrence records are associated with their individual images. Because each row at this stage corresponds to a unique GBIF occurrence, all images associated with a given occurrence subsequently remain within the same partition. The validation set is used for model selection.

\paragraph{Random test set.}
We independently sample a random test partition from the remaining non-ToL-200M occurrences using the same occurrence-level splitting procedure. This benchmark measures recognition under the empirical distribution of the curated GBIF corpus while ensuring that no occurrence is shared with the training or validation partitions. 

\paragraph{Occurrence-per-taxon test set.}
During model development, we additionally construct a taxon-balanced diagnostic set by selecting one GBIF occurrence for each represented taxon from the remaining data. All images subsequently associated with the selected occurrence remain grouped together. Although balanced at the occurrence-selection stage, variation in the number of images associated with individual occurrences means that the resulting image-level benchmark is not strictly balanced across taxa. We therefore use this set only as a development diagnostic and do not include it in the final reported evaluation. 

\paragraph{Biodiversity-weighted sets.}
To construct biodiversity-weighted test sets, we use freely available spatial species-richness maps from \texttt{biodiversitymapping.org} for birds, mammals, and amphibians. These maps combine species-range information to estimate the number of species occurring within each geographic region. For each eligible held-out occurrence, we extract the richness value at its geographic location and use this value as a sampling weight. We then sample up to ten occurrences per taxon without replacement, such that occurrences from regions of greater mapped biodiversity are more likely to be represented while retaining taxonomic coverage. This produces evaluation distributions that preferentially sample high-richness regions for which suitable held-out observations are available. The resulting sets contain 132,556 bird, 32,151 mammal, and 31,761 amphibian datapoints, respectively.

All remaining occurrences not assigned to a held-out partition are assigned to training. We subsequently retrieve the media metadata associated with each occurrence to obtain image download links and construct WebDataset shards containing image--text--metadata triplets. Because a single GBIF occurrence may contain multiple images, the number of resulting training triplets exceeds the number of unique occurrences. Final partition statistics are reported in Table~\ref{tab:ds_splits}.

\begin{table*}[t]
\centering
\small
\setlength{\tabcolsep}{4pt}
\caption{
Training and evaluation partitions. We report the number of unique GBIF occurrences and resulting image--text--metadata triplets for each partition.
}
\label{tab:ds_splits}
\begin{tabular}{lrrl}
\toprule
Partition & \# Occurrences & \# Triplets & Purpose \\
\midrule
Train: ToL-200M overlap
& 17,803,090 & 30,579,182 & Training \\
Train: non-ToL-200M
& 10,934,605 & 18,677,996 & Training \\
Total train
& 28,737,695 & 49,257,178 & Training \\
\midrule
Validation
&  111,577 &192,470 & Model selection \\
Test
& 111,577 & 193,379 & Standard evaluation \\
Occurrence-per-taxon test
& 145,580 & 308,871 & Development diagnostic \\
Bird biodiversity-weighted
& 75,449 & 132,555 & Biodiversity-weighted evaluation \\
Mammal biodiversity-weighted
& 16,264 & 32,150 & Biodiversity-weighted evaluation \\
Amphibian biodiversity-weighted
& 16,572 & 31,760 & Biodiversity-weighted evaluation \\
\midrule
Total & 29,214,714 & \textbf{50,148,363} & \\
\bottomrule
\end{tabular}
\end{table*}

\subsection{MLP configuration in ablation study}\label{app:mlp}
The MLP uses three parallel branches (each with hidden dimensions 256, 512, 1024, 1024, and 1024), followed by projection to 768-dimensional embedding space; the three branch outputs are summed. These dimensions were chosen to give the MLP an approximately similar architecture and parameter count as the RFF variant, to allow a fair comparison.

\subsection{Neural Prior}
\label{app:neural-prior}

We implement a species-specific spatiotemporal prior adapted from
\citet{macaodha2019presence}. The model consists of an MLP receiving
geographical coordinates, day of year, and time of day, producing a
768-dimensional representation. Species-specific logits are obtained
through dot products with learned 768-dimensional taxonomic embeddings.

We train the model using a sampled approximation of the presence-only
objective described in the original work. For each observed occurrence,
the objective encourages a positive prediction for the corresponding
taxon while penalising predictions for other taxa at the same location.
We approximate the latter term by sampling 512 negative taxa per
minibatch, excluding each observation's positive taxon from its
negative set. An additional background term penalises species
predictions at geographical locations sampled uniformly over the
sphere, with independently sampled temporal coordinates.

At inference, we combine the neural prior's sigmoid scores with
BioCLIP~2 image probabilities using fixed multiplicative fusion:

\begin{equation}
s_y(x,m)
=
\log P_{\mathrm{image}}(y\mid x)
+
\log \sigma(\ell_y(m)),
\end{equation}

where $P_{\mathrm{image}}(y\mid x)$ is obtained by applying a
softmax to BioCLIP~2 image--text similarities using its
pretrained logit scale, and $\ell_y(m)$ is the neural prior's
output logit for taxon $y$ given ecological metadata $m$.

\subsection{Implementation Details}
\label{app:implementation}

All models were trained on a single 40GB NVIDIA A100 GPU using the PyTorch library for Python. Training utilised a minibatch size of 1536 and mixed-precision computation with \texttt{bfloat16}. We optimised trainable parameters using AdamW with an initial learning rate of $5\times10^{-6}$, weight decay of $0.01$, and gradient clipping at $1.0$. The learning rate followed a cosine schedule with $T_{\mathrm{max}}=50$ and a minimum learning rate of $1\times10^{-7}$. All models were trained for at most 80 epochs in stage 1 and 30 epochs for stage 2, checkpoint selection is described below. The contrastive temperature was fixed at $\tau=0.07$ \citep{chen2020simclr}. Training and dataset randomisation were controlled with fixed independent seeds ($42$ and $43$, respectively).

During stage 1, we train the ecological encoder for up to 80 epochs while keeping the BioCLIP~2 text encoder frozen. We use an initial learning rate of $1\times10^{-4}$ with a cosine schedule.  Checkpoints are selected using validation ecological--text R@5, with early stopping after five epochs without improvement. 

For stage 2, we initialise the ecological encoder from the given stage 1 checkpoint and jointly adapt it with the text encoder for up to 30 epochs. The visual encoder remains frozen throughout the process. We use an initial learning rate of $5\times10^{-6}$ with a cosine schedule. The schedule uses $T_{\mathrm{max}}=50$ and a minimum learning rate of $1\times10^{-7}$. We adapt the text encoder using Partial Connection Adaptation (PaCA) \citep{woo2025paca}, with rank $r=16$ and scaling parameter $\alpha=16$, applied to the output projection of each attention layer. To reduce computational and memory requirements, we pre-compute the visual embeddings and reuse them throughout training. One training epoch comprises 32,038 minibatches, requiring approximately five hours on our hardware.

Stage 2 checkpoints are selected using the harmonic mean of validation image--text R@1 and ecological--text R@5. Because these metrics differ substantially in magnetude, each is normalised by its maximum validation value over the training run before computing the harmonic menan. For the image--text-only baseline, checkpoints are selected directly using validation image--text R@1. 

For stage 3, we initialise the model following stage~2 and freeze the visual, text and ecological encoders. The network receives the concatenation of the $L_2$-normalised visual and ecological embeddings, producing a 768-dimensional vector of fusion weights through a sigmoid activation. Stage~3 is trained for a single epoch only; only the gating network is optimised, with a learning rate of $1\times10^{-4}$. 

\subsection{Model Sizes} \label{sec:sizes}
Table~\ref{tab:sizes} reports the parameter counts of the ecological encoder architectures, as measured using PyTorch. The neural prior contains substantially more parameters due to its species-specific output embeddings, which require 768 additional parameters per taxon. A linear growth in parameter count with species number is an important consideration when scaling to larger taxonomic vocabularies. In contrast, our ecological encoder does not require species-specific output parameters. Furthermore, the full RFF encoder contains around 75\% the parameters of the MLP baseline (10.54M versus 14.18M), while achieving higher retrieval accuracy. 

\begin{table*}[!htp]
    \centering
    \caption{Comparison of ecological encoder architectures, input modalities, and parameter counts as reported by PyTorch.}
    \label{tab:sizes}
    \begin{tabular}{lcccc}
        \toprule
        \textbf{Encoder} & \textbf{Location} & \textbf{Day of Year} & \textbf{Time of Day} & \textbf{\# Parameters} \\
        \midrule
        RFF       & $\checkmark$ & $\times$ & $\times$ & 10,530,177 \\
        RFF       & $\checkmark$ & $\checkmark$ & $\times$ & 10,536,321 \\
        RFF  & $\checkmark$ & $\checkmark$ & $\checkmark$ & 10,542,465 \\
        MLP Baseline               & \checkmark & \checkmark & \checkmark & 14,180,353 \\
        Neural Prior               & \checkmark & \checkmark & \checkmark & 120,099,840 \\
        \bottomrule
    \end{tabular}
\end{table*}

\subsection{Latitudinal Accuracy Curves}
\label{app:latitudes}

\begin{figure}[!htp]
\centering
\includegraphics[width=\linewidth]{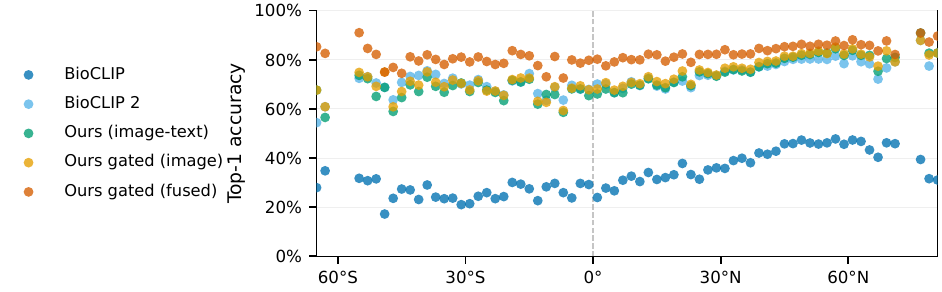}
\caption{Top-1 taxonomic retrieval accuracy as a function of latitude for BioCLIP, BioCLIP~2, and variants of our model. Points show empirical accuracy within \(2^\circ\) latitude bins.}
\label{fig:latitude_accuracy}
\end{figure}

To visualise latitudinal variation in recognition performance, we group predictions into \(2^\circ\) latitude bins and compute R@1 within each bin as the mean proportion of correctly retrieved datapoints. Bins containing fewer than 15 datapoints are excluded. We then fit an unweighted cubic spline to the resulting per-bin accuracies using seven knots. The spline is evaluated only over the latitude range containing available data, avoiding extrapolation beyond the sampled range. Uncertainty bands are estimated using 500 bootstrap resamples of the latitude bins, refitting the spline for each resample and reporting the 2.5th and 97.5th percentiles of the resulting predictions as a 95\% bootstrap interval. For transparency, we additionally provide a version of Figure~\ref{fig:main} in which the underlying per-bin accuracies are shown directly alongside the fitted curves (Figure~\ref{fig:latitude_accuracy}).

\subsection{Further Properties}
\label{app:further}

\begin{figure}[!htp]
    \centering

    \includegraphics[width=\linewidth]{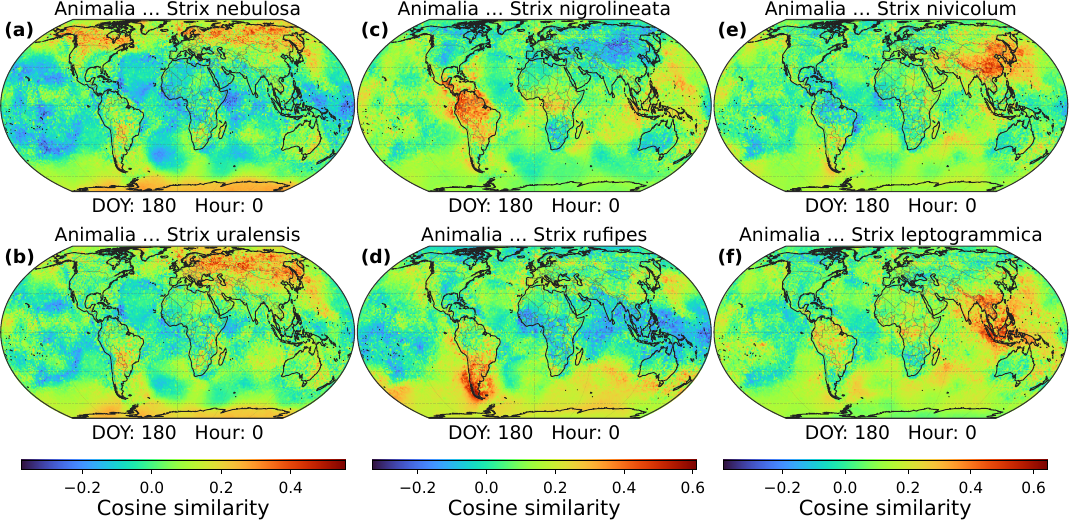}
    \caption{Cosine similarity for each $1^\circ \times 1^\circ$ latitude--longitude cell at midnight on day 180 of the year and the full taxonomic name of six species in the owl genus \textit{Strix}: \textbf{(a)} \textit{Strix nebulosa}, \textbf{(b)} \textit{Strix uralensis}, \textbf{(c)} \textit{Strix nigrolineata}, \textbf{(d)} \textit{Strix rufipes}, \textbf{(e)} \textit{Strix nivicolum}, and \textbf{(f)} \textit{Strix leptogrammica}.}
    \label{fig:owls}

    \includegraphics[width=\linewidth]{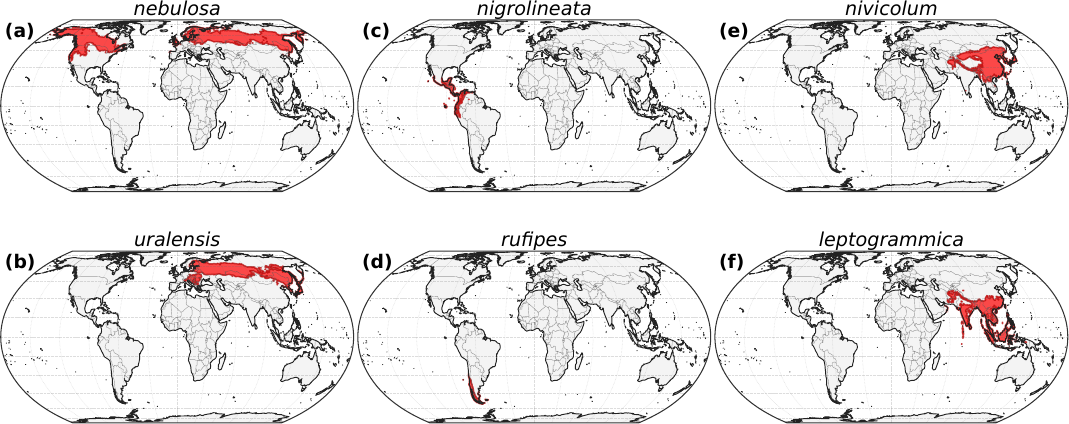}
    \caption{Estimated geographic ranges of six \textit{Strix} species derived from iNaturalist range data: \textbf{(a)} \textit{Strix nebulosa}, \textbf{(b)} \textit{Strix uralensis}, \textbf{(c)} \textit{Strix nigrolineata}, \textbf{(d)} \textit{Strix rufipes}, \textbf{(e)} \textit{Strix nivicolum}, and \textbf{(f)} \textit{Strix leptogrammica}.}
    \label{fig:strix_ranges}
\end{figure}

We note that the ecological encoder can learn distinct geographic representations for closely related species within the same taxonomic genus. In Figure~\ref{fig:owls}, we visualise context--text similarity maps for six owl species within the genus \textit{Strix}. Despite their close taxonomic relationship, each species exhibits a distinct spatial pattern, with high-similarity regions occurring in different parts of its estimated geographic range as shown when compared with Figure~\ref{fig:strix_ranges}. This suggests that the learned ecological representation captures specific geographic structure rather than collapsing closely related taxa into a common genus-level distribution. 

\subsection{Code and Data Availability}

To support reproducibility, we provide the training and
evaluation code, along with scripts for downloading and
preprocessing the GBIF data, as supplementary materials.
The implementation details and dataset construction
procedures are documented in the preceding sections.

\end{document}